\pdfoutput=1
\documentclass[10pt,twocolumn,letterpaper]{article}

\usepackage[pagenumbers]{cvpr}

\usepackage{array}
\usepackage{tabularx}
\usepackage{multirow}
\usepackage{microtype}
\usepackage{placeins}

\definecolor{cvprblue}{rgb}{0.21,0.49,0.74}
\usepackage[pagebackref,breaklinks,colorlinks,allcolors=cvprblue]{hyperref}

\newcommand{\best}[1]{\textbf{#1}}
\newcolumntype{Y}{>{\raggedright\arraybackslash}X}
\newcolumntype{P}[1]{>{\raggedright\arraybackslash}p{#1}}

\title{Beyond Text Coordinates: A Dorsal Pathway for Vision-Language-Action Models}

\author{Xiwen Chen$^{1,2,*}$, Zelin Li$^{1,*}$, Zhiruo Zhou$^{1,3,*}$,\\
Chenwei Wang$^{4}$, Huiming Chen$^{5}$, Xiaojun Zhu$^{1,\dagger}$, Houde Liu$^{1,\dagger}$\\[3pt]
{\normalsize $^{1}$SIGS, Tsinghua University, China \quad $^{2}$Shanghai Jiao Tong University, China}\\
{\normalsize $^{3}$Wuhan University of Technology, China \quad $^{4}$Spring Fall Technologies, UK}\\
{\normalsize $^{5}$City University of Hong Kong, Hong Kong SAR, China}\\[2pt]
{\small $^{*}$Equal contribution.\quad $^{\dagger}$Correspondence: {\tt\small chiellini.lee@gmail.com}, {\tt\small zhu.xiaojun@sz.tsinghua.edu.cn}}
}

\begin{document}

% Fig. 1 (architecture) is the teaser at the top of page 1, below the title block.
\twocolumn[{%
\renewcommand\twocolumn[1][]{#1}%
\maketitle
\vspace{-8pt}
\centering
\captionsetup{type=figure}
\includegraphics[width=\textwidth]{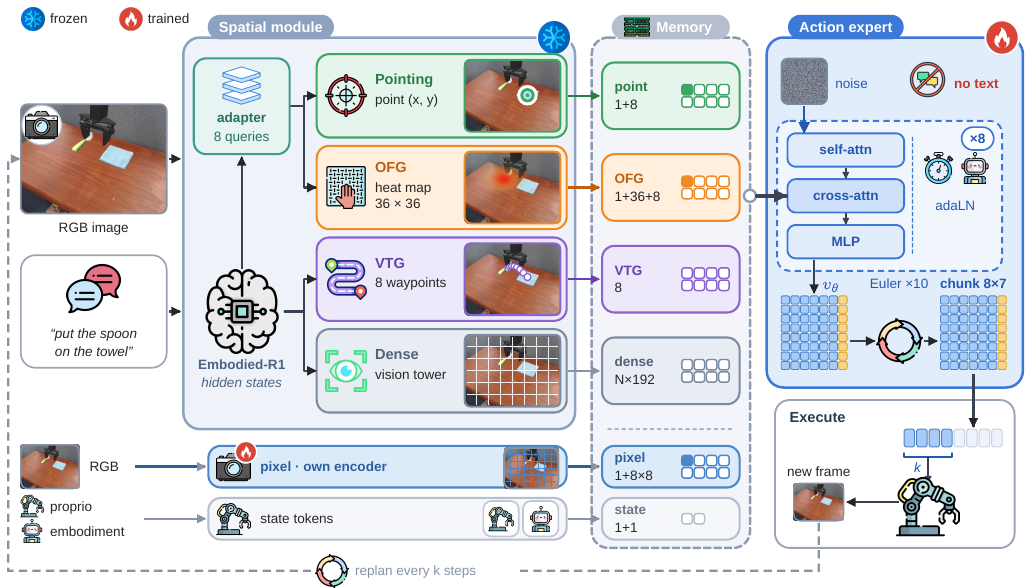}
\captionof{figure}{Architecture overview. A frozen Embodied-R1 backbone with Pointing, OFG, and VTG heads emits typed spatial tokens; a flow-matching action expert conditioned on these tokens, without any text input, outputs action chunks executed by the robot.}
\label{fig:architecture}
\vspace{8pt}
}]

\begin{abstract}
Physical AI needs models that turn language into precise physical action. Yet embodied vision-language models and vision-language-action (VLA) models often express spatial grounding as autoregressive text coordinates, which must be generated number by number and parsed back into pixels, or as opaque action tokens, which hide the spatial rationale from inspection. We present a vision-language-action model built around a dorsal pathway that reads geometry directly from the hidden states of a frozen embodied vision-language backbone, which keeps the ventral role of recognizing and reasoning. Lightweight typed heads emit normalized points, object-functional grounding (OFG) heatmaps, and visual trace grounding (VTG) waypoints, and a flow-matching action expert conditioned on them produces robot actions. The expert receives no text, so language reaches control only as geometry, and every instruction-dependent decision must pass through an inspectable spatial interface. Removing the typed tokens at test time cuts success by 25.0--44.1 points across the three benchmarks, and an expert trained without them falls from 80.8\% to 9.0\% on LIBERO-Goal. Under official evaluation protocols, our model achieves SOTA performance on SimplerEnv WidowX (78.1\%) among the compared systems, without reinforcement learning or test-time search, and reaches 73.9\% on Google Robot and 86.3\% on LIBERO; the typed readouts are 6.68--6.90$\times$ faster than text-coordinate decoding. On a physical pick-place task, our model surpasses a $\pi_{0.5}$ policy trained separately with the same method and data, 80.7\% vs.\ 52.7\%. These results establish a dorsal pathway of typed spatial tokens as an efficient, inspectable bridge from language reasoning to physical action.
\end{abstract}

\section{Introduction}

Large vision-language-action (VLA) models can connect observations, language instructions, and robot behavior, but their output interface remains a bottleneck. Many manipulation subtasks first require an explicit spatial commitment: the point to touch, the functional part to use, or the short visual trace an executor should follow. Autoregressive text coordinates are convenient for prompting, yet they make geometry an afterthought: the model must spend tokens spelling out numbers, the evaluator must parse strings back into pixels, and dense part-level evidence is discarded before execution. Direct action tokens avoid parsing, but they also hide the spatial rationale that a robot stack or human auditor may need to inspect.

\begin{figure*}[t]
\centering
\includegraphics[width=\textwidth]{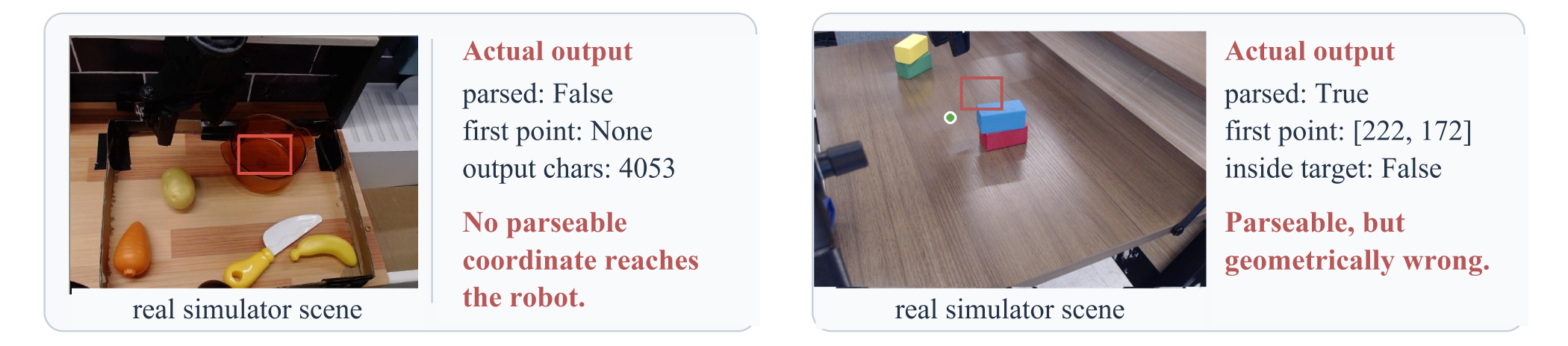}
\caption{Representative text-coordinate failures. \textbf{Left:} generation yields no parseable coordinate. \textbf{Right:} \texttt{[222, 172]} is parseable but lies outside the target region.}
\label{fig:text-coordinate-failures}
\end{figure*}

Figure~\ref{fig:text-coordinate-failures} separates two interface failures observed in representative simulator cases: text generation can fail before producing valid geometry, and a syntactically valid coordinate can still be spatially wrong.

The central claim of this paper is that embodied grounding should be treated as typed interface prediction rather than text-coordinate generation. Referring points, functional regions, and visual traces are related but not identical targets: a point is sparse, an affordance is often a dense part-level region, and a trace is temporally structured. Collapsing them into one output distribution can create negative interference even when they share a visual-language backbone, while serializing all of them as text makes downstream execution slower and less stable.

This formulation is grounded in the vision-for-action and population-readout view of computation: downstream readouts decode spatial variables from distributed internal activity instead of serializing them through the system that represents them \cite{mishkin1983,goodale1992,milner2008,andersen2002,cisek2007}. In these terms, the vision-language backbone plays the ventral role of recognizing and reasoning about what is seen, and the typed heads form the dorsal pathway that reads out where and how to act.

We propose a complete VLA built on this principle (Figure~\ref{fig:architecture}). An embodied vision-language backbone is kept frozen, and three lightweight heads (Pointing, OFG, and VTG) read spatial intent directly from its multimodal hidden states: a referring point, a functional-contact heatmap, and a visual trace. These typed outputs, together with compact dense visual tokens, condition a flow-matching action expert that emits closed-loop action chunks. The expert receives no text tokens: the backbone's language reasoning and visual observation are fused into geometry by the spatial heads, and language reaches the controller only in that form. The design inherits the reasoning and observation capacity of the pretrained VLM while removing coordinate serialization and token-by-token generation from the control path.

The same typed heads also drive a deterministic pick-place contract: a source-conditioned OFG grasp cue and a Pointing placement target lifted through a motion-planning backend. This contract system is itself a strong executor, and we use it as a teacher: in simulation it generates demonstrations, and the action expert learns to reproduce them from RGB observations and the instruction alone.

Experiments show that the typed readouts preserve grounding quality and run 6.68--6.90$\times$ faster than text decoding, that language reaches actions only through the typed tokens, that our model is competitive under official multi-benchmark protocols and leads the compared systems on WidowX, and that on a real robot, trained with the same method and data as a $\pi_{0.5}$ baseline, it substantially surpasses it.

Our contributions are:
\begin{itemize}
\item We give vision-language-action models a dorsal pathway: the frozen embodied VLM keeps the ventral role of recognizing and reasoning, while typed heads read out where and how to act and condition a text-free flow-matching expert, so language reaches control only as geometry. It reaches SOTA on SimplerEnv WidowX (78.1\%) among the compared systems, without RL or test-time search, and generalizes across three benchmarks and a physical robot; trained without the typed tokens, the expert falls from 80.8\% to 9.0\% on LIBERO-Goal.
\item Lightweight typed heads read a point, a functional heatmap, and a visual trace straight from the VLM's hidden states, which already hold this geometry; the point and heatmap heads generalize across five grounding suites, beating the backbone's text generation at 6.68--6.90$\times$ the speed.
\item One typed interface also drives a contract-based teacher whose simulated demonstrations train the expert; on a physical robot, our model surpasses an identically trained $\pi_{0.5}$, 80.7\% vs.\ 52.7\%.
\end{itemize}

\section{Related Work}

Generalist robot policies and VLA systems adapt large pretrained models to robot action spaces, from embodied multimodal models and Robotics Transformers to cross-embodiment datasets and open robot policies \cite{palme2023,rt12023,rt22023,openx2024,octo2024,openvla2024,pizero2024}. This line of work has improved policy learning, action parameterization, and inference throughput, but it mainly asks how perception and language should become actions. We ask a complementary interface question: what spatial representation should be exposed before final execution? We answer with typed geometry (Sec.~\ref{sec:method}).

Spatial structure has long been useful for manipulation. Neuroscience distinguishes object recognition from action-facing visuomotor representations, including posterior-parietal intention maps and competing affordance-like action candidates \cite{mishkin1983,goodale1992,milner2008,andersen2002,cisek2007}. Robot learning makes a compatible move: Transporter Networks preserve spatial feature maps, CLIPort combines semantic ``what'' and spatial ``where'' pathways, and PerAct discretizes 3D voxel actions \cite{transporter2020,cliport2021,peract2023}. Recent grounding-centric work extends this idea to embodied reasoning: RoboPoint predicts spatial affordance keypoints from language instructions \cite{robopoint2025}, FSD studies seeing-to-doing affordance grounding \cite{fsd2025}, Embodied-R1 trains a vision-language model to point at manipulation-relevant targets \cite{embodiedr12025}, HAMSTER guides a low-level policy with a VLM-predicted 2D path \cite{hamster2025}, and MolmoAct generates depth tokens and a visual trace before its action tokens \cite{molmoact2025}. These systems show that spatial outputs can bridge VLM reasoning and robot behavior, but they generate geometry as text or tokens that must be parsed back into pixels; we decode typed geometry (a point, a functional heatmap, and a waypoint trace) directly from hidden states.

\paragraph{Action experts and conditioning interfaces.}
Flow-matching and diffusion action heads now dominate high-rate control: $\pi_0$ attaches a flow expert to a vision-language model \cite{pizero2024}, GR00T N1 pairs an Eagle VLM with a flow-matching DiT that cross-attends to the full token stream \cite{grootn12025}, CogACT conditions a DiT on a single vision-language cognition token \cite{cogact2024}, and $\pi_{0.5}$ conditions its expert on predicted subtask text \cite{intelligence2025pi05}. In all of these systems, language reaches the action head as token streams or language-conditioned features; where spatial supervision exists, it is an auxiliary loss rather than the interface. Our model inverts this design. Its expert receives no text token and cross-attends to the typed, spatially supervised readouts, so the instruction can reach actions only as geometry: this fuses the backbone's text reasoning and visual observation into the representation a controller can consume directly and makes the spatial rationale inspectable at every step. The typed interface also complements action-sequence policies such as Diffusion Policy and ACT \cite{diffusionpolicy2023,act2023} by exposing structured spatial targets before low-level action generation.

\section{Method}
\label{sec:method}

\paragraph{Overview.}
At each decision step the policy receives an RGB observation $o_t$ (plus a wrist image and proprioception where the benchmark provides them) and an instruction $\ell$, and returns an action chunk $a_{t:t+7}$. Our model factorizes this mapping through a typed spatial interface,
\[
\begin{split}
\pi\bigl(a_{t:t+7}\mid o_t,\ell\bigr)&=p_\theta\bigl(a_{t:t+7}\mid \mathbf{s}_t,\mathbf{c}_t\bigr),\\
\mathbf{s}_t&=g_\phi(h_t),\qquad h_t=\mathrm{VLM}(o_t,\ell),
\end{split}
\]
where $h_t$ are the hidden states of the frozen embodied VLM, $g_\phi$ is the typed module described next, which reads the point, the functional heatmap, and the trace from them, and $\mathbf{c}_t$ collects the instruction-free inputs of the expert: dense vision-tower tokens, a small pixel path, and the wrist image and proprioception where present. Since $\ell$ enters only through $h_t$, it can influence the action only through $\mathbf{s}_t$. The two parts are trained separately: the module first, then kept frozen, and the expert afterwards on the frozen module's typed outputs for the demonstration frames, so training and deployment consume the same interface. At test time the module runs live, and at every replanning step the expert integrates ten Euler steps from noise to one chunk.

\subsection{Typed Hidden-State Spatial Readout}

Our model decodes geometry-specific robot targets directly from shared multimodal hidden states. Figure~\ref{fig:architecture} summarizes the readout and its typed outputs.

Let $e\in\{\mathrm{pt},\mathrm{ofg},\mathrm{vtg}\}$ index a spatial expert and let $H_{\mathrm{mm}}^e=\{h_i^e\}_{i=1}^{N}$ denote its Embodied-R1 multimodal states. Our model reuses one backbone architecture, base weights, and Grounding Adapter body, while each specialist retains its own LoRA, learned queries, and decoder state \cite{lora2021}. For the point and OFG experts, the shared adapter body projects the sequence into a grounding space and reads it with expert-specific task-conditioned queries:
\[
\begin{split}
X_e &= W_h^e H_{\mathrm{mm}}^e + P_e,\\
A_e &= \operatorname{softmax}\!\left(
\frac{(Q_eW_Q^e)(X_eW_K^e)^\top}{\sqrt d}\right),\\
G_e &= \operatorname{FFN}_e\!\left(A_eX_eW_V^e\right),
\qquad g_e=\operatorname{Pool}(G_e),
\end{split}
\]
where $P_e$ supplies sequence position, $G_e$ preserves a fixed set of grounded tokens, and $g_e$ is its global summary. The point and OFG experts use eight grounding queries; the VTG expert lets learned temporal queries attend directly to the full multimodal sequence.

\paragraph{Pointing head.}
A learned pointer query $q_{\mathrm{pt}}$ selects the grounded evidence needed for one image location and emits it as a normalized coordinate,
\[
(\hat x,\hat y)=\sigma\!\left(W_p\operatorname{LN}\!\left(A_{\mathrm{pt}}(G_{\mathrm{pt}}W_V)\right)+b_p\right)\in[0,1]^2,
\]
without generating or parsing coordinate text.

\paragraph{OFG head.}
OFG preserves spatial extent instead of collapsing the source to one token. The global grounded summary modulates the visual tower's 2D feature map through FiLM~\cite{film2018} before a convolutional heatmap decoder \cite{agd20k2022}:
\[
F'_{\mathrm{ofg}}=\gamma(g_{\mathrm{ofg}})\odot F_{\mathrm{vis}}
+\beta(g_{\mathrm{ofg}}),\qquad
\hat H_{\mathrm{ofg}}=f_{\mathrm{hm}}(F'_{\mathrm{ofg}}),
\]
whose peak is the execution-facing functional contact.

\paragraph{VTG head.}
Learned waypoint queries $q_t^\tau$ with temporal encodings attend to the multimodal sequence in order,
\[
\begin{split}
z_t^\tau &= \operatorname{Attn}(q_t^\tau,H_{\mathrm{mm}}^{\mathrm{vtg}}),\\
\hat\tau_t &= \sigma(W_\tau z_t^\tau+b_\tau),\qquad t=1,\ldots,T,
\end{split}
\]
emitting $T=8$ normalized image-space waypoints that describe a visual trace rather than low-level robot actions.

Each head is supervised on the geometry it serves, with the weights used in all reported training: the point and OFG experts use a unit-weight SmoothL1 point loss and heatmap loss, and the VTG expert minimizes
\[
\mathcal{L}_{\mathrm{vtg}}=0.5\,\mathcal{L}_{\mathrm{traj}}+0.1\,\mathcal{L}_{\mathrm{grid}}+0.05\,\mathcal{L}_{\mathrm{causal}}+0.05\,\mathcal{L}_{\mathrm{smooth}},
\]
where $\mathcal{L}_{\mathrm{traj}}$ is the waypoint SmoothL1 term, $\mathcal{L}_{\mathrm{grid}}$ and $\mathcal{L}_{\mathrm{causal}}$ are grid and causal auxiliary terms, and $\mathcal{L}_{\mathrm{smooth}}$ regularizes grounded-token smoothness. Box, region, language-modeling, and legacy reconstruction terms are inactive (weight zero) in all reported experts.

\subsection{Flow-Matching Action Expert}
\label{sec:expert}

The action expert converts the typed interface into closed-loop control. Its memory $M$ assembles (i) the \emph{typed spatial tokens}: the normalized point, the OFG heatmap pooled to a $6\times6$ grid, and the eight-waypoint trace, each with its grounded tokens and type/position embeddings; (ii) dense vision-tower tokens compressed to 192 dimensions by PCA; (iii) a small trainable DINOv2-S~\cite{dinov22023} pixel path ($224$\,px, $8\times8$ pooling plus a class token); and, per embodiment, wrist images, proprioception, and an embodiment token. \textbf{No text token is included}: language can reach the expert only through the spatially supervised heads, and Sec.~\ref{sec:ablation} tests this directly with removal and sole-input probes.

The expert is an adaLN-Zero diffusion transformer~\cite{dit2023} of eight blocks (width 512, eight heads) that denoises an eight-step, seven-DoF action chunk. Writing the typed tokens as $\mathbf{s}=(\hat p,\hat H_{\mathrm{ofg}},\hat\tau_{1:T})$ with their grounded tokens and embeddings, the dense and pixel tokens as $\mathbf{v}$ and $\mathbf{f}$, and the embodiment token as $\mathrm{emb}(e)$, the expert memory is the token-axis concatenation
\[
M=\bigl[\,\mathrm{emb}(\mathbf{s});\ \mathbf{v};\ \mathbf{f};\ \mathrm{emb}(e)\,\bigr].
\]
Each block updates a noised chunk $x_t$ through self-attention over the chunk, cross-attention to the memory, and an MLP, all modulated by a conditioning vector $z$ produced from the flow timestep and the embodiment token:
\[
\begin{split}
h &= x_t+\mathrm{SA}\bigl(\mathrm{LN}_1(z\odot x_t)\bigr),\\
h' &= h+\mathrm{XAttn}\bigl(\mathrm{LN}_2(z\odot h),\,M\bigr),\\
x_t^{+} &= h'+\mathrm{MLP}\bigl(\mathrm{LN}_3(z\odot h')\bigr).
\end{split}
\]
Training minimizes a rectified-flow objective~\cite{rectifiedflow2022,flowmatching2022}
\[
x_t=(1-t)\,\epsilon+t\,a,\qquad
\mathcal{L}_{\mathrm{flow}}=\bigl\lVert v_\theta(x_t,t,M)-(a-\epsilon)\bigr\rVert_2^2,
\]
with $\epsilon\sim\mathcal N(0,I)$, $t$ sampled logit-normal, and actions normalized per embodiment by quantiles. A deterministic head trained jointly with the flow loss (Huber on actions, logistic on the gripper) serves rollouts where sampling variance hurts; inference integrates the learned velocity field with ten Euler steps. The expert has 87.3M parameters (65.0M excluding the pixel path). Architecture details appear in the Supplement.

\subsection{Training and Data}
\label{sec:training}

\begin{figure*}[t]
\centering
\includegraphics[width=\textwidth]{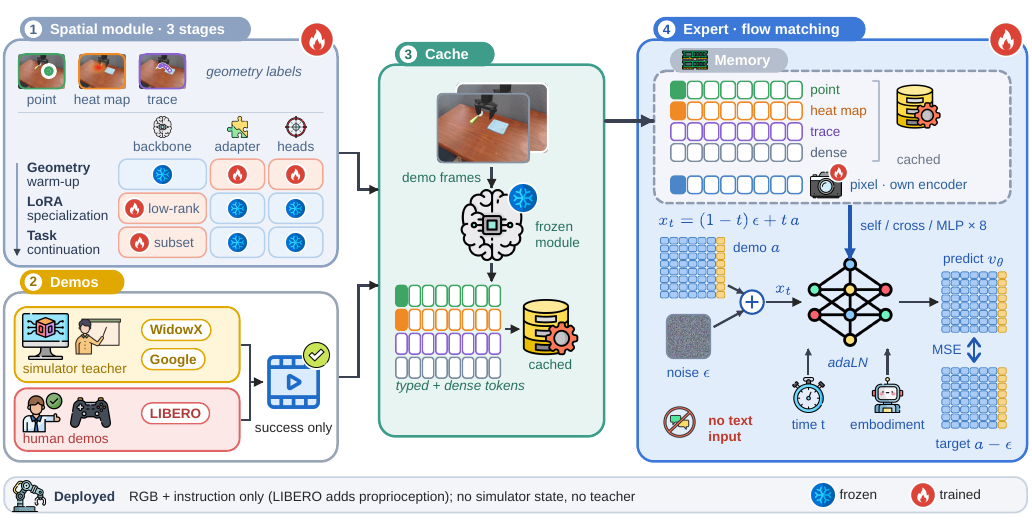}
\caption{Training pipeline. The typed module is trained in stages (geometry warm-up, LoRA specialization, task continuation). The action expert is trained on WidowX and Google Robot from teacher rollouts of the contract-based system (privileged simulator state is used only to generate demonstrations) and from official human demonstrations on LIBERO; the backbone stays frozen throughout.}
\label{fig:training-schedule}
\end{figure*}

\paragraph{Typed module.}
The module is trained in three stages (Figure~\ref{fig:training-schedule}): a geometry warm-up updates the adapter, learned queries, and head decoders; LoRA specialization updates only low-rank backbone parameters for each spatial expert \cite{lora2021}; task continuation updates only the required subset, e.g.\ the source-conditioned OFG head that must resolve the instructed source instance while preserving functional contact.

\paragraph{Action expert.}
The expert is trained per embodiment from demonstrations. LIBERO uses the official human demonstrations. WidowX and Google Robot use simulated demonstrations generated by the contract-based teacher: the same frozen typed heads (source-conditioned OFG for picking and Pointing for placing, with Google-adapted variants on Google Robot), lifted to robot-frame targets through simulator depth and segmentation and executed by a motion-planning backend, augmented with gripper-yaw alignment and, for Google Robot pick, closed-loop tracking. Privileged state is used only to generate demonstrations; the student consumes RGB observations and the instruction alone. New demonstration layouts keep a minimum distance from every official evaluation layout (the sum of source and target distances to the nearest official pair is at least 4\,cm; 1.5\,cm for eggplant rings and 2.5\,cm for Google pick), only episodes whose final step succeeds are kept, and demonstrations are extended by holding the final state to the truncation boundary, matching the evaluator's final-step success definition. We declare these settings wherever they apply; a student trained directly on real Bridge data \cite{bridgedata2023} does not solve any official WidowX episode, which motivates the teacher. On Google Robot, the two task families (pick, move near) are served by one expert each. Training schedules, normalization, and hyperparameters appear in the Supplement.

\section{Experiments}
\label{sec:experiments}

\subsection{Evaluation Questions and Protocol}

Four questions structure the evaluation.
\par\noindent\textbf{Q1: Interface.} Do the typed readouts preserve task-appropriate grounding quality?
\par\noindent\textbf{Q2: Language pathway.} Is the typed interface genuinely load-bearing for instruction-dependent control, or can the expert bypass it?
\par\noindent\textbf{Q3: Control.} Does the composed VLA control competitively under official multi-benchmark protocols?
\par\noindent\textbf{Q4: Deployment.} Do the gains transfer to a physical robot, and does the interface reduce inference cost?

\paragraph{Protocol.}
We evaluate on SimplerEnv WidowX (four tasks: spoon on towel, carrot on plate, cube stacking, and eggplant in basket, with the official 24-episode inventory per task), SimplerEnv Google Robot visual matching (the official inventory of twelve pick-coke-can conditions and four move-near conditions), and LIBERO (all four suites, 40 tasks with all 50 official initial states per task) \cite{simpler2024,libero2023}. Actions are re-queried every few executed steps (two on WidowX, four on Google Robot, eight on LIBERO), and LIBERO actions come from the deterministic head. Success is the official evaluator's final-step task completion: the evaluator does not stop at intermediate successes, so a policy must hold the task state through the episode boundary. Grounding quality uses point-in-region sample success and normalized trajectory errors. Training-seed protocol and confidence intervals are reported in the Supplement. Experiments used 40-GB NVIDIA A100 and dual 48-GB RTX A6000 GPUs; complete hardware, software, and seed records appear in the Supplement.

\paragraph{Implementation details.}
The backbone is Embodied-R1, a 36-layer Qwen2.5-VL language stack of width 2048 \cite{embodiedr12025,qwen25vl2025}. The pixel encoder trains at $0.3\times$ the main learning rate. WidowX trains from scratch for 12,000 steps (batch 128, learning rate $2\times10^{-4}$, EMA 0.998); Google Robot starts from the Fractal-data stage and trains 10,000 steps (batch 96, $1.5\times10^{-4}$, 300 warmup steps); LIBERO trains in two stages totaling 13,500 steps (batch 48, $1.5\times10^{-4}$) with wrist images and official proprioception. Confidence intervals are Wilson 95\% intervals, and paired differences use a layout-piece-paired bootstrap with 20,000 resamples (Supplement).

\subsection{Main Results}
\label{sec:main-results}

\begin{table*}[!t]
\centering
\small
\setlength{\tabcolsep}{6.0pt}
\begin{tabular*}{\textwidth}{@{\extracolsep{\fill}}lccc@{}}
\toprule
Method & SimplerEnv WidowX & SimplerEnv Google & LIBERO \\
\midrule
OpenVLA \cite{openvla2024} & 43.4 & 27.7 & 76.5 \\
SpatialVLA \cite{spatialvla2025} & 42.7 & \best{75.1} & 78.1 \\
GR00T N1.5 \cite{grootn12025} & 62.0 & 52.4 & -- \\
$\pi_0$-FAST \cite{fast2025} & -- & 61.9 & 85.5 \\
Embodied-R1 \cite{embodiedr12025} & 56.2 & -- & 79.4 \\
SoFar \cite{sofar2025} & 58.3 & 74.9 & -- \\
TBD-VLA \cite{tbdvla2026} & 66.8 & -- & -- \\
Magma \cite{magma2025} & -- & 68.4 & -- \\
Fast-ThinkAct \cite{fastthinkact2026} & -- & 68.7 & 89.7 \\
MolmoAct \cite{molmoact2025} & -- & 71.6 & 86.6 \\
VITA \cite{vitacvpr2026} & 71.5 & 57.4 & -- \\
MemoryVLA \cite{memoryvla2025} & 71.9 & -- & -- \\
Hume \cite{hume2025} & 72.6 & -- & -- \\
Embodied-R1.5 \cite{embodiedr152026} & 74.0 & -- & \best{97.3} \\
\textbf{Ours} & \best{78.1} & 73.9 & 86.3 \\
\bottomrule
\end{tabular*}
\caption{Action success (\%) under official benchmark protocols. Baseline rows quote each method's published numbers (-- : not listed): the Google column reports published three-task visual-matching averages, whereas our model is evaluated on the two-task official inventory, and LIBERO baselines are predominantly per-suite fine-tuned. On Google Robot, our model assigns one action expert per task family (pick, move near); its training-seed protocol is described in the Supplement.}
\label{tab:main-results}
\end{table*}

Table~\ref{tab:main-results} compares our model with published results of recent generalist and reasoning-augmented VLAs. Our model achieves SOTA performance on SimplerEnv WidowX among the compared systems, and reaches 73.9\% on Google Robot and 86.3\% on LIBERO, without reinforcement learning or test-time search.

On WidowX, it exceeds the strongest recent systems (Embodied-R1.5, Hume, MemoryVLA, and VITA) as well as its own Embodied-R1 backbone, with gains concentrated on the tasks that stress thin-object contact and source-instance disambiguation. On Google Robot, it leads MolmoAct, Fast-ThinkAct, $\pi_0$-FAST, and GR00T N1.5 despite the protocol difference noted in the caption. Because published protocols differ slightly, we flag each entry's protocol in the caption rather than forcing re-evaluation. Table~\ref{tab:per-task} breaks the headline numbers down per task and per suite; the Google inventory spans two task families, each served by its own expert (Sec.~\ref{sec:training}).

\begin{table}[!t]
\centering
\footnotesize
\setlength{\tabcolsep}{2.5pt}
\begin{tabular*}{\columnwidth}{@{\extracolsep{\fill}}lccccc@{}}
\toprule
WidowX & Carrot & Eggplant & Spoon & Stack & Total \\
\midrule
Rate (\%) & 87.5 & 72.9 & 85.4 & 66.7 & \best{78.1} \\
\midrule
LIBERO & Spatial & Object & Goal & Long & Total \\
\midrule
Rate (\%) & 74.0 & 99.0 & 83.4 & 88.8 & \best{86.3} \\
\bottomrule
\end{tabular*}
\caption{Per-task and per-suite success (\%) of the configurations reported in Table~\ref{tab:main-results}; per-seed records are retained in the project archive.}
\label{tab:per-task}
\end{table}

\subsection{Is the Typed Interface Load-Bearing?}
\label{sec:ablation}

\begin{table}[!t]
\centering
\footnotesize
\setlength{\tabcolsep}{3.0pt}
\begin{tabular*}{\columnwidth}{@{\extracolsep{\fill}}llccc@{}}
\toprule
Configuration & Main inputs & WidowX & Google & LIBERO \\
\midrule
Intact & typed + dense + pixel & 78.1 & 73.9 & 86.3 \\
w/o typed tokens & dense + pixel & $-2.4$ & $-13.1$ & $-19.4$ \\
w/o pixel path & typed + dense & $-17.5$ & $-6.1$ & $-20.3$ \\
\bottomrule
\end{tabular*}
\caption{Intact success (\%, Table~\ref{tab:main-results}) and change in points without typed tokens (training-time removal) or without the pixel path, relative to matched intact runs (Supplement).}
\label{tab:input-ablation}
\end{table}

\begin{figure}[!t]
\centering
\includegraphics[width=\columnwidth]{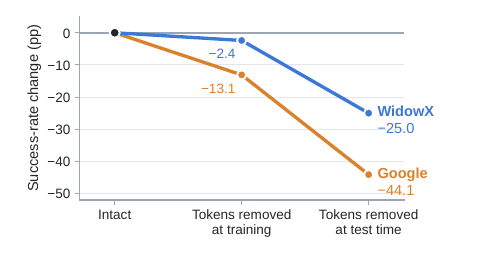}
\caption{Change in success rate (percentage points) when the typed tokens are removed at training or at test time, relative to the intact system.}
\label{fig:ablation-lines}
\end{figure}

If the action expert could bypass the typed tokens, the interface would be decorative. Figure~\ref{fig:ablation-lines} and Table~\ref{tab:input-ablation} show it cannot. Concretely, test-time removal zeroes the typed outputs of the running module, training-time removal retrains the expert without typed tokens, and the last probe removes the expert's own pixel path so that it sees only the frozen module's typed and dense tokens.

Removing the typed tokens at test time lowers success by 44.1 points on Google Robot, 32.2 on LIBERO, and 25.0 on WidowX. Training the expert \emph{without} typed tokens from scratch hurts WidowX far less ($-2.4$), since each WidowX scene carries a single instruction and language adds little information there. The loss sits where only the instruction identifies the target: Google Robot's move-near suite ($-27.5$ points) and LIBERO-Goal, whose ten tasks share one scene and which falls from 80.8\% to 9.0\% (details in the Supplement).

Conversely, feeding the expert only the frozen module's outputs (typed and dense tokens), with no pixel path at all, still retains most of the intact success on all three benchmarks (Table~\ref{tab:input-ablation}), confirming that the module's tokens, not the pixel path, carry the instruction. We disclose that the expert includes a small trainable pixel encoder and report both directions of this probe; per-probe configurations are listed in the Supplement.

\paragraph{Why removal hurts.}
The zeroing probe does more than delete a feature: it severs the only path by which the instruction can influence actions. Because the expert has no text input, a zeroed system is conditionally blind to language, and the near-total collapse on Google Robot localizes exactly this pathway. The residual success under zeroing on WidowX is consistent with its single-instruction scenes, where a language-agnostic policy can still solve a large share of episodes from visual routine alone. The training-time probe completes the picture: an expert trained without typed tokens from the start can learn visual routines, but it cannot learn which object to push when the choice is verbal, and the move-near and LIBERO-Goal collapses quantify precisely that deficit.

\subsection{Analysis}
\label{sec:analysis}

\begin{figure*}[!t]
\centering
\includegraphics[width=\textwidth]{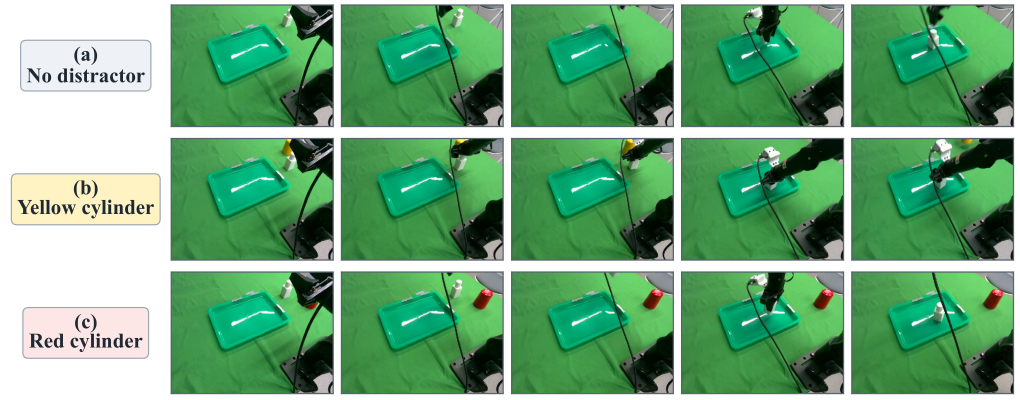}
\caption{Representative successful real-robot rollouts across three visual contexts, each ordered from initialization to stable release.}
\label{fig:real-robot-deployment}
\end{figure*}

\paragraph{Interface grounding quality.}
Table~\ref{tab:native} evaluates the readouts on native grounding benchmarks. Our model matches its Embodied-R1 backbone on sparse referring points while raising part-level functional grounding by more than sixteen points, showing that typed heads strengthen, rather than trade off, the geometry each task needs. On ordered outputs, the VTG head records a normalized RMSE of 0.104 on VABench-V (Supplement). Table~\ref{tab:cross-dataset} extends the comparison to five cross-dataset suites against text generation from the same backbone: Pointing dominates referring expressions, OFG dominates affordance datasets, and both heads exceed Embodied-R1 text generation on every suite.

\begin{table}[!htbp]
\centering
\footnotesize
\setlength{\tabcolsep}{2.5pt}
\begin{tabular*}{\columnwidth}{@{\extracolsep{\fill}}lcc@{}}
\toprule
Model & \shortstack{VABench-P\\acc. $\uparrow$} & \shortstack{Part-Afford.2K\\acc. $\uparrow$} \\
\midrule
GPT-4o \cite{gpt4o2024} & 9.3 & 10.2 \\
ASMv2 \cite{asmv22024} & 10.1 & 13.8 \\
RoboBrain \cite{robobrain2025} & 7.0 & 25.3 \\
Qwen2.5-VL \cite{qwen25vl2025} & 9.9 & 23.4 \\
RoboPoint \cite{robopoint2025} & 19.1 & 27.6 \\
FSD \cite{fsd2025} & 61.8 & 9.6 \\
Embodied-SFT \cite{embodiedr12025} & 50.5 & 39.4 \\
Embodied-R1 \cite{embodiedr12025} & 63.7 & 40.9 \\
Ours & \best{64.3} & \best{57.3} \\
\bottomrule
\end{tabular*}
\caption{Native point-in-region grounding accuracy (\%). Our model uses its Pointing head for VABench-P and its OFG head for the full Part-Affordance-2K run.}
\label{tab:native}
\end{table}

\begin{table}[!htbp]
\centering
\footnotesize
\setlength{\tabcolsep}{1.8pt}
\renewcommand{\arraystretch}{0.92}
\begin{tabular*}{\columnwidth}{@{\extracolsep{\fill}}lccc@{}}
\toprule
Suite & \shortstack{Ours\\Point} & \shortstack{Ours\\OFG} & \shortstack{Embodied-R1\\Text Generation} \\
\midrule
RefCOCO \cite{refcoco2016} (PIM) & \best{40.7} & 22.2 & 10.6 \\
RefCOCO (PIB) & \best{56.1} & 36.0 & 25.9 \\
AGD20K (PIM) & 53.9 & \best{64.4} & 39.9 \\
Part-Aff.2K (PIM) & 47.7 & \best{57.3} & 40.9 \\
RoboAff. (PIM) & \best{11.5} & 9.8 & 2.4 \\
\bottomrule
\end{tabular*}
\caption{Cross-dataset point-in-mask (PIM) and point-in-bbox (PIB) accuracy (\%).}
\label{tab:cross-dataset}
\end{table}

\paragraph{Interface-level runtime.}
Table~\ref{tab:runtime} measures inference from multimodal hidden states to typed spatial outputs under a shared external protocol. The geometric readouts are 6.68--6.90$\times$ faster than autoregressive text decoding, which is the interface-level efficiency gained by eliminating coordinate serialization and token-by-token generation.

\begin{table}[!htbp]
\centering
\scriptsize
\setlength{\tabcolsep}{1.6pt}
\renewcommand{\arraystretch}{0.92}
\begin{tabular*}{\linewidth}{@{\extracolsep{\fill}}lrrr@{}}
\toprule
System & Total (s) & Per sample (s) & Speedup \\
\midrule
OFG head & 1,274.61 & 0.434 & 6.90$\times$ \\
Pointing head & 1,316.29 & 0.448 & 6.68$\times$ \\
Embodied-R1 text decoder & 8,798.06 & 2.993 & 1.00$\times$ \\
\bottomrule
\end{tabular*}
\caption{Known-head runtime from hidden states to typed spatial outputs.}
\label{tab:runtime}
\end{table}

\paragraph{Where the remaining gap lives.}
The contract-based teacher solves nearly every official WidowX episode (97.9\%), bounding what distillation can transfer; the student's residual failures concentrate in the placement stage (eggplant-in-basket) and pre-grasp acquisition. On Google Robot, the gap is dominated by open-loop pushing physics rather than perception: even the teacher with ground-truth state plateaus well below ceiling on move near, which is why we report the per-task-family expert configuration. These bounds delimit what interface improvements alone can deliver and mark closed-loop, geometry-aware execution as the next leverage point.

\subsection{Real-Robot Deployment}
\label{sec:real-robot-deployment}

\begin{figure}[!t]
\centering
\includegraphics[width=\columnwidth]{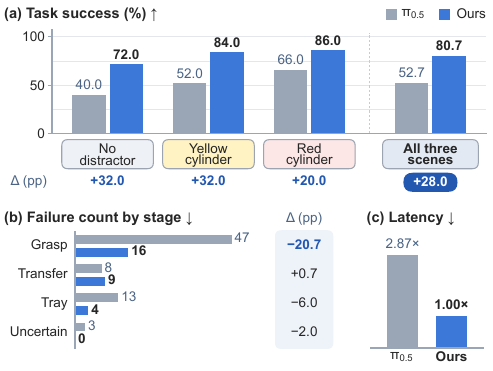}
\caption{Autonomous PiPER outcomes, 50 trials per scene and system. \textbf{(a)} Success rate (\%) and the change $\Delta$ in points from $\pi_{0.5}$ to ours. \textbf{(b)} Failures over all 150 trials by stage (pre-lift grasp, post-grasp transfer/drop, tray arrival without upright release, uncertain), with $\Delta$ in points. \textbf{(c)} Latency relative to ours. Counts per scene are in the Supplement.}
\label{fig:real-robot-results}
\end{figure}

We evaluate autonomous pick-place on an AgileX PiPER. Both systems are trained separately with the same training method and the same demonstration data: a $\pi_{0.5}$ policy baseline \cite{intelligence2025pi05} and our model. Each system then acts fully autonomously through the same dual-camera perception-to-control stack across three visual contexts (no distractor, a yellow-cylinder distractor, and a red-cylinder distractor), with 50 trials per context. The endpoint is full task completion: the designated part of the white composite object must be grasped and lifted, positioned upright in the green tray, and stably released.

Across all three contexts, our model surpasses the identically trained $\pi_{0.5}$ system (Figure~\ref{fig:real-robot-results}), with 121 of 150 trials succeeding against 79 of 150 for $\pi_{0.5}$ (+28.0 points; 95\% Newcombe--Wilson interval $[17.5,\,37.7]$). Each failed trial is coded with exactly one failure stage, and the failure-stage analysis shows the gains concentrate at the intended control boundaries: pre-lift grasp failures fall by two thirds and tray-arrival failures by two thirds, while post-grasp transfer remains the residual bottleneck. Figure~\ref{fig:real-robot-deployment} traces representative successes from approach through stable release. Under the same perception-to-control stack, $\pi_{0.5}$ also runs at $2.87\times$ the latency of our model.

\section{Discussion and Conclusion}

The brain separates recognizing what is seen from acting on it; we give vision-language-action models the same split. A frozen embodied VLM keeps the ventral (``what'') role of recognizing and reasoning, while a dorsal pathway of typed heads reads out where and how to act and a text-free expert turns that geometry into action, so language reaches control only as geometry. Beyond text coordinates, this makes control efficient and inspectable, sets the best SimplerEnv WidowX result among the compared systems, remains competitive on Google Robot and LIBERO, and beats an identically trained $\pi_{0.5}$ on a real robot. Where to act need not be spelled out as text; it can be read out of the hidden states that already hold it. The same typed heads also drive the teacher that trains the expert. We believe a dorsal pathway is a practical route from embodied VLMs to physical action.

\paragraph{Future work.}
We will extend the dorsal pathway toward closed-loop, geometry-aware execution and broader structured task decompositions. Because the typed readouts live in image space rather than in any robot's action space, cross-robot transfer is a natural next step.

{
    \small
    \bibliographystyle{ieeenat_fullname}
    \bibliography{references}
}

\clearpage
\appendix
\maketitlesupplementary
\renewcommand{\arraystretch}{0.84}
\renewcommand{\thetable}{S\arabic{table}}
\renewcommand{\theHtable}{S\arabic{table}}
\setcounter{table}{0}
\renewcommand{\thefigure}{S\arabic{figure}}
\renewcommand{\theHfigure}{S\arabic{figure}}
\setcounter{figure}{0}

\section{Implementation and Coordinate Conversion}

\begin{table}[ht]
\centering
\small
\setlength{\tabcolsep}{4pt}
\begin{tabularx}{\columnwidth}{@{}lY@{}}
\toprule
Item & Setting \\
\midrule
Backbone & Embodied-R1; 36-layer Qwen2.5-VL language stack with width 2048 \\
Adaptation & shared Grounding Adapter body, typed heads, and expert-specific LoRA \\
Deployment contract & fixed OFG PICK and Pointing PLACE for reported pick-place systems \\
Point output & normalized image coordinates \\
OFG output & functional heatmap and contact peak \\
VTG output & 8 normalized image-space waypoints \\
Zeroed legacy losses & box, region, language-modeling, and legacy reconstruction terms \\
\bottomrule
\end{tabularx}
\caption{Implementation settings for the reported spatial readouts.}
\label{tab:impl}
\end{table}

\paragraph{Audited architecture.}
Table~\ref{tab:head-architecture} reports the instantiated architecture of the
archived expert checkpoints. The dimensions and layer counts are taken from
checkpoint tensor names and shapes, rather than from constructor defaults. We
count one FFN block as two linear layers with one nonlinearity between them;
cross-attention (CA) counts exclude backbone self-attention.

\begin{table*}[!t]
\centering
\fontsize{10pt}{11.2pt}\selectfont
\setlength{\tabcolsep}{2.2pt}
\begin{tabularx}{\textwidth}{@{}P{0.105\textwidth}P{0.205\textwidth}P{0.205\textwidth}P{0.225\textwidth}Y@{}}
\toprule
Block & Input, width, and queries & Attention depth & FFN / decoder structure & Output and other parameters \\
\midrule
Language backbone
& 36 blocks; model width 2048; 16 query heads and 2 key/value heads
& Fused multimodal self-attention; no added CA
& One gated FFN per block, $2048\!\rightarrow\!11008\!\rightarrow\!2048$, SiLU
& Embodied-R1 base weights; maximum context 128k \\

Vision encoder
& 32 blocks; width 1280; 16 heads; merged output width 2048
& Windowed self-attention with full-attention blocks 7/15/23/31
& One FFN per block, $1280\!\rightarrow\!3420\!\rightarrow\!1280$, SiLU
& $14\!\times\!14$ patches; spatial merge factor 2 \\

Expert LoRA
& Applied to $q/k/v/o$ projections in all 36 language blocks
& Adds no standalone CA layer
& Rank 32, scale $\alpha=64$, dropout 0.1
& Independent LoRA state is retained for each expert \\

Grounding Adapter
& $2048\!\rightarrow\!1024\!\rightarrow\!1024$ projection; eight learned queries for Pointing/OFG
& One 8-head query-to-sequence CA layer
& One FFN block with two linear layers, $1024\!\rightarrow\!4096\!\rightarrow\!1024$, GELU
& Position MLP $2\!\rightarrow\!1024\!\rightarrow\!1024$; global mean of grounded tokens \\

Pointing head
& One learned pointer query; eight grounded tokens; projected image features of width 1024
& One 8-head pointer-to-grounded CA plus two 8-head pointer-to-visual CA layers
& Three FFN blocks, each $1024\!\rightarrow\!2048\!\rightarrow\!1024$, GELU
& $\mathrm{Linear}(1024,2)$ and sigmoid; one normalized point; confidence and box outputs disabled \\

OFG head
& ViT map with 2048 channels plus a 1024-D grounded global condition
& No CA inside the heatmap decoder; conditioning comes from the preceding adapter
& $3\!\times\!3$ conv $2048\!\rightarrow\!256$; two $4\!\times\!4$ stride-2 deconvs; FiLM $1024\!\rightarrow\!512$
& $1\!\times\!1$ conv $256\!\rightarrow\!1$; $4\times$ heatmap upsampling; normalized argmax contact \\

VTG head
& Full multimodal sequence projected $2048\!\rightarrow\!1024$; 64 temporal queries pooled to 8 waypoints
& Three decoder layers, each with 8-head self-attention and one 8-head CA layer
& Three FFN blocks, each $1024\!\rightarrow\!4096\!\rightarrow\!1024$; one refinement pass
& Pooling $65536\!\rightarrow\!8192$; per-waypoint $\mathrm{Linear}(1024,2)$ and sigmoid \\
\bottomrule
\end{tabularx}
\caption{Final checkpoint architecture for the shared Embodied-R1 base and the three typed spatial experts. CA denotes cross-attention. Layer counts describe the active inference path.}
\label{tab:head-architecture}
\end{table*}

The active Pointing path therefore contains four CA layers end to end: one in
the Grounding Adapter and three in the Pointing decoder. The OFG path contains
the adapter CA followed by a convolutional heatmap decoder, for one CA layer in
total. The selected direct-attend VTG path bypasses the Grounding Adapter and
uses three decoder CA layers (plus three decoder self-attention layers). Although
the VTG checkpoint retains inactive adapter tensors for compatibility, these
tensors are not consumed by the reported VTG forward path. DINOv2 features,
point confidence, box prediction, grid classification, and distribution heads
are disabled in the reported experts.

\section{Typed Tokens and the Action Expert}

\begin{figure*}[!t]
\centering
\includegraphics[width=\textwidth]{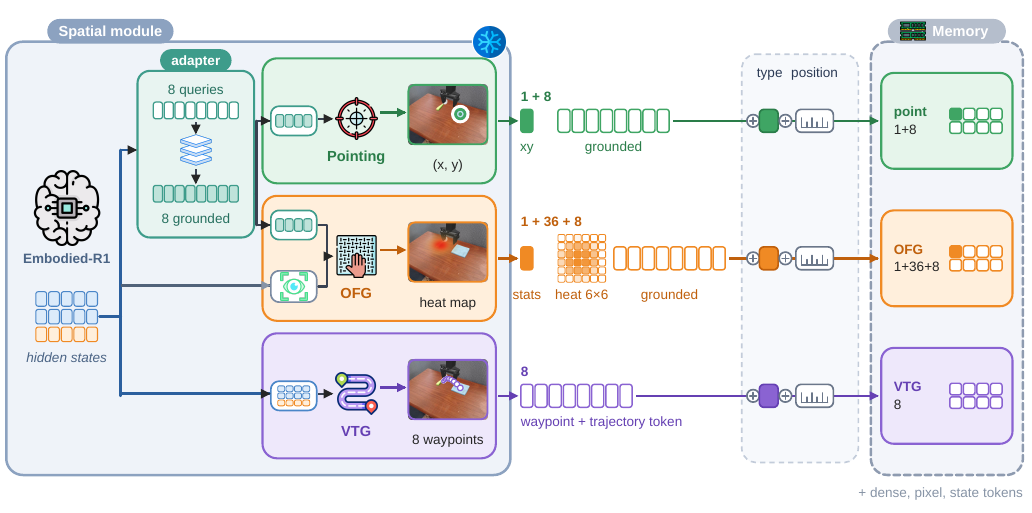}
\caption{Typed-token composition. The Grounding Adapter and the three heads emit the normalized point, the pooled OFG heatmap, and the waypoint trace, each with its grounded tokens and type/position embeddings.}
\label{fig:supp-tokens}
\end{figure*}

\begin{figure*}[!t]
\centering
\includegraphics[width=\textwidth]{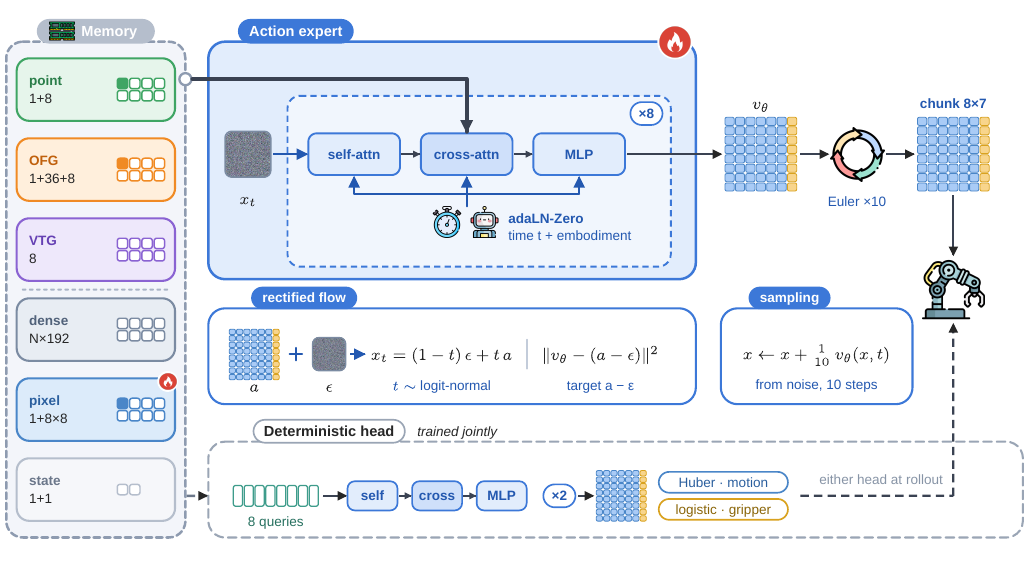}
\caption{Action expert internals. The expert memory, adaLN-Zero blocks, the rectified-flow training objective with the jointly trained deterministic head, and Euler sampling.}
\label{fig:supp-expert}
\end{figure*}

\paragraph{Token composition.}
The expert memory contains (i) the typed spatial tokens: the normalized point with its grounded tokens, the OFG heatmap pooled to a $6\times6$ grid with its grounded tokens, and the eight-waypoint trace with its trajectory tokens, each carrying type and position embeddings; (ii) dense vision-tower tokens compressed to 192 dimensions by PCA; (iii) a small trainable DINOv2-S pixel path operating at $224$\,px with $8\times8$ pooling plus a class token; and, per embodiment, wrist images, proprioception, and an embodiment token. No text token is included.

\paragraph{Expert architecture.}
The expert is an adaLN-Zero diffusion transformer: eight blocks of width 512 and eight heads, alternating self-attention over the eight-step, seven-DoF action chunk with cross-attention to the memory, conditioned on the flow timestep and the embodiment. Parameter budget: 87.3M in total, 65.0M excluding the pixel path.

\paragraph{Training.}
Training minimizes the rectified-flow objective with logit-normal timestep sampling; the deterministic head is trained jointly (Huber loss on actions, logistic loss on the gripper) and shares the expert memory. Actions are normalized per embodiment by $1\%/99\%$ quantiles and clipped; the pixel-encoder learning rate is $0.3\times$ the main rate. Inference integrates the velocity field with ten Euler steps. Per-embodiment schedules: WidowX trains from scratch for 12{,}000 steps (batch 128, lr $2\times10^{-4}$, EMA 0.998); Google Robot initializes from the Fractal-data stage and trains 10{,}000 steps (batch 96, lr $1.5\times10^{-4}$, 300 warmup steps); LIBERO trains in two stages totaling 13{,}500 steps (batch 48, lr $1.5\times10^{-4}$) with wrist images and official proprioception. Evaluation replans every 2 (WidowX), 4 (Google Robot), or 8 (LIBERO) executed steps.

\paragraph{Typed-module stages.}
The typed module is trained first and then kept frozen; the expert is trained afterwards on the frozen module's typed outputs for the demonstration frames, so training and deployment consume the same interface. The module is trained in three stages: a geometry warm-up updates the adapter, learned queries, and head decoders; LoRA specialization updates only low-rank backbone parameters for each spatial expert; and task continuation updates only the required subset, e.g.\ the source-conditioned OFG head that must resolve the instructed source instance while preserving functional contact. On Google Robot, the two task families (pick, move near) are served by one expert each.

\section{Head Training and Evaluation Protocols}\label{sec:head-protocols}

This section separates the training and selection source of each spatial head from the metric used in its reported diagnostic. It also records where the project metric differs from a public benchmark metric, so that results with different target geometries are not conflated.

\begin{table}[!htbp]
\centering
\small
\setlength{\tabcolsep}{2.5pt}
\begin{tabularx}{\columnwidth}{@{}P{0.24\columnwidth}YY@{}}
\toprule
Readout & Training / evaluation source & Metric and scope \\
\midrule
Pointing / VABench-P & In-domain pointing data; VABench-P head-inference split & PIB; selected-head evaluation \\
Pointing / FSD & Selected pointing expert; FSD pipeline split & PIB/AUC; pipeline diagnostic \\
OFG / Part-Affordance-2K & Generalist OFG heatmap data; full runner split & PIM; full-split reproduced evaluation \\
VTG / VABench-V & Visual-trajectory data; 300-example native evaluation & Normalized RMSE 0.1042; ADE 0.1368; FDE 0.1493 \\
\bottomrule
\end{tabularx}
\caption{Training and evaluation provenance for typed spatial heads; rows are project-local diagnostics.}
\label{tab:selected-head-provenance}
\end{table}

\begin{table}[!htbp]
\centering
\small
\setlength{\tabcolsep}{2.5pt}
\begin{tabularx}{\columnwidth}{@{}P{0.22\columnwidth}P{0.23\columnwidth}Y@{}}
\toprule
Dataset / split & Project metric & Protocol and accounting \\
\midrule
RefCOCO-RFT subset & PIM and mask-derived PIB & Not standard REC IoU; audited reference masks; empty outputs fail \\
AGD20K Seen & Single point in affordance mask & Public heatmap metrics differ; one peak per example; empty outputs fail \\
AGD20K Unseen & Single point in affordance mask & Same accounting as Seen \\
Part-Affordance-2K full run & Part-affordance PIM & Repository full-split runner; empty outputs fail \\
RoboAfford mask test & Strict single PIM & Stress test; low absolute scores retained \\
\bottomrule
\end{tabularx}
\caption{Metric and accounting details for the external spatial-interface diagnostics.}
\label{tab:proxy-protocol}
\end{table}

\paragraph{Suite composition and split construction.}
The shared external suite contains 2,940 samples: 189 from the RefCOCO-RFT test parquet, 1,675 from AGD20K Seen, 540 from AGD20K Unseen, 198 from the complete Part-Affordance-2K test parquet, and 338 from the public RoboAfford test split. RefCOCO-RFT and Part-Affordance-2K follow parquet row order, AGD20K enumerates sorted ZIP entries within each official split, and RoboAfford uses the Hugging Face \texttt{test} split. The same construction is used for trained-head and Embodied-R1 text-generation evaluation. The full-run launcher sets the per-source cap above every available split size.

\begin{figure*}[!t]
\centering
\includegraphics[width=\textwidth]{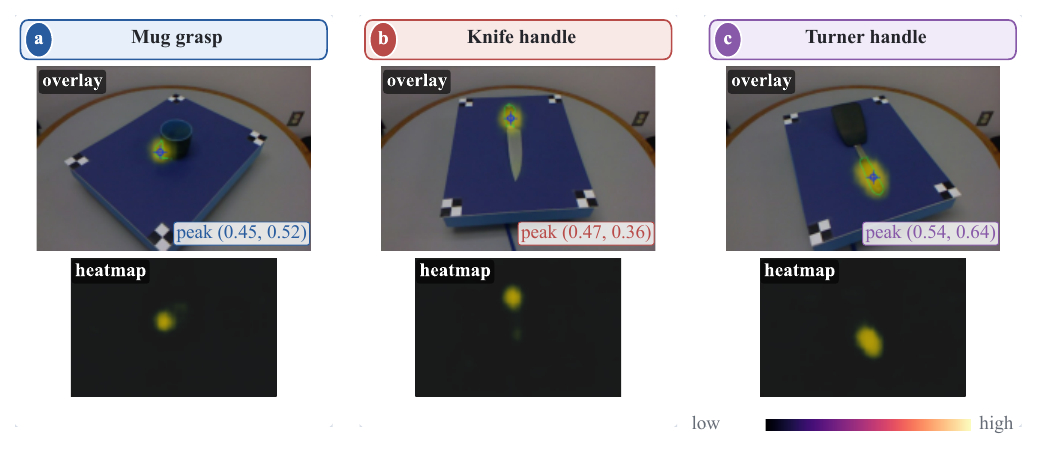}
\caption{Representative OFG predictions on part-affordance images. Heatmaps preserve functional-part extent, while the marked peak identifies the contact passed to downstream execution.}
\label{fig:supp-ofg-qualitative}
\end{figure*}

\section{Cross-Dataset Geometry Diagnostics}

These diagnostics standardize outputs as points and score PIM/PIB, isolating spatial grounding from downstream control. Pointing is strongest on referring expressions (RefCOCO, RoboAffordance), whereas OFG is strongest on affordance datasets (AGD20K) and raises full Part-Affordance-2K PIM from 40.9\% with Embodied-R1 text generation to 57.3\%. The crossover supports expert-specific output geometries rather than one serialized coordinate interface.

\begin{table}[!htbp]
\centering
\footnotesize
\setlength{\tabcolsep}{1.8pt}
\renewcommand{\arraystretch}{0.92}
\begin{tabular*}{\columnwidth}{@{\extracolsep{\fill}}llccc@{}}
\toprule
Suite & Metric & \shortstack{Ours\\Point} & \shortstack{Ours\\OFG} & \shortstack{Embodied-R1\\Text Generation} \\
\midrule
RefCOCO & PIM & \textbf{40.7\%} & 22.2\% & 10.6\% \\
RefCOCO & PIB & \textbf{56.1\%} & 36.0\% & 25.9\% \\
AGD20K & PIM & 53.9\% & \textbf{64.4\%} & 39.9\% \\
Part-Aff.2K & PIM & 47.7\% & \textbf{57.3\%} & 40.9\% \\
RoboAff. & PIM & \textbf{11.5\%} & 9.8\% & 2.4\% \\
\bottomrule
\end{tabular*}
\caption{Cross-dataset PIM/PIB accuracy (\%).}
\label{tab:external}
\end{table}

Pointing, OFG, and Embodied-R1 text generation are evaluated on the same cross-dataset samples. Each trained head emits one point, while text generation can emit multiple points; sample-level success therefore keeps the comparison independent of candidate count (Section~\ref{sec:head-protocols}, suite composition).

\section{NORA-1.5 Transfer Record}

The frozen NORA-1.5 backbone with the transferred OFG/contact readout preserves horizontal-pose success and improves laid-vertical success under the shared wrapper, recording transfer of the typed interface to a second embodied backbone.

\begin{table}[!htbp]
\centering
\small
\setlength{\tabcolsep}{4pt}
\begin{tabular*}{\columnwidth}{@{\extracolsep{\fill}}llr@{}}
\toprule
Method & Pose & Success \\
\midrule
NORA base & Horizontal & 100.0 \\
+ OFG/contact & Horizontal & \textbf{100.0} \\
NORA base & Laid vert. & 89.0 \\
+ OFG/contact & Laid vert. & \textbf{95.0} \\
\bottomrule
\end{tabular*}
\caption{NORA-1.5 transfer of the OFG/contact readout (\%).}
\label{tab:nora-transfer}
\end{table}

\section{Source-Conditioned OFG Adaptation}

The final pick-place composition assigns source-conditioned OFG to PICK and Pointing to PLACE. The Embodied-R1 base, Pointing/VTG query and decoder modules, and executor remain frozen. Starting from the selected Stage-A OFG checkpoint, Stage C (the task-continuation stage of the main paper) jointly updates the OFG LoRA, shared Grounding Adapter body, OFG query token, and heatmap decoder. Training combines dense source-mask reconstruction, source-over-distractor ranking, and distractor suppression on role-swapped multicolor layouts.

\begin{center}
\small
\setlength{\tabcolsep}{4pt}
\begin{tabular}{@{}lr@{}}
\toprule
Updated parameter group & Learning rate \\
\midrule
OFG LoRA & $5\!\times\!10^{-6}$ \\
Shared Grounding Adapter body & $1\!\times\!10^{-5}$ \\
OFG query token & $5\!\times\!10^{-5}$ \\
OFG heatmap decoder & $5\!\times\!10^{-5}$ \\
\bottomrule
\end{tabular}
\captionof{table}{Stage-C source-conditioned OFG optimization groups.}
\label{tab:stage-c-training}
\end{center}

The data split contains disjoint role-swapped source/target color pairs and layouts for optimization, checkpoint selection, and frozen testing. Epoch three is selected from validation performance before the frozen test is evaluated. At shared multi-expert inference, the standalone OFG LoRA state is remapped to the pipeline's \texttt{ofg} adapter so that the Pointing \texttt{default} adapter remains unchanged.

\begin{table*}[!t]
\centering
\small
\setlength{\tabcolsep}{5pt}
\begin{tabular*}{\textwidth}{@{\extracolsep{\fill}}lrrrr@{}}
\toprule
OFG checkpoint & \shortstack{Frozen source\\hit} & \shortstack{Frozen distractor\\hit} & \shortstack{Online source\\selection} & \shortstack{Online task\\success} \\
\midrule
Stage A & 109/144 (75.7) & 19/144 (13.2) & 34/48 (70.8) & 30/48 (62.5) \\
\textbf{Stage C} & \textbf{143/144 (99.3)} & \textbf{1/144 (0.7)} & \textbf{48/48 (100.0)} & \textbf{43/48 (89.6)} \\
\bottomrule
\end{tabular*}
\caption{Source-conditioned OFG adaptation on frozen multicolor Stack data. Values are successful cases and rates (\%). Online results use the fixed OFG PICK and Pointing PLACE contract.}
\label{tab:stage-c-source-selection}
\end{table*}

On the same 48 online cases, Attention PICK with the identical Pointing PLACE target completes 40/48, while Stage C completes 43/48. On the unmodified held-out Stack task, Stage C improves the earlier OFG checkpoint from 14/24 to 22/24. On the standard baked-texture Stack variant used in the main four-task evaluation, Stage C and Attention both complete 24/24. These results establish source-conditioned OFG as a direct PICK readout under the fixed deployment contract without asserting universal OFG superiority.

\par\medskip
\noindent\begin{minipage}{\columnwidth}
\subsection{VTG Planner-Boundary Check}

The VTG readout is also checked at a real CuRobo motion-planning boundary. The check uses fixture depth and calibration after image-space waypoint prediction; it does not represent full online VTG execution and is not attributed to the Bridge/WidowX success comparisons.

\begin{center}
\centering
\small
\setlength{\tabcolsep}{5pt}
\begin{tabularx}{\columnwidth}{@{}Yrr@{}}
\toprule
Planner-boundary stage & Completed & Total \\
\midrule
Eligible VTG handoffs & 224 & 236 \\
Robot-frame planner requests & 32 & 32 \\
Planned motion segments & 256 & 256 \\
\bottomrule
\end{tabularx}
\captionof{table}{CuRobo planner-boundary smoke test. Counts cover handoff and planning calls, not complete online task rollouts.}
\label{tab:curobo-boundary}
\end{center}
\end{minipage}

\section{In-Sim Teacher Demonstration Protocol}

WidowX and Google Robot demonstrations are generated in simulation by the contract-based teacher: the same frozen typed heads (source-conditioned OFG for PICK, Pointing for PLACE), lifted to robot-frame targets through simulator depth and segmentation and executed by a collision-checked motion-planning backend. The WidowX teacher adds gripper-yaw alignment before grasping; the Google Robot teacher uses the unified contract (Google-adapted OFG for pick, adapted Pointing for move near, no fallback) with closed-loop pick tracking. Privileged simulator state is used only inside the teacher for demonstration generation; the student consumes RGB observations and the instruction alone.

Demonstration layouts are newly composed and keep a minimum distance from every official evaluation layout (the sum of source and target distances to the nearest official pair is at least 4\,cm; 1.5\,cm for eggplant rings and 2.5\,cm for Google pick). Only episodes whose final step succeeds are retained, and retained demonstrations are extended by holding the final state to the truncation boundary, matching the official evaluator's final-step success definition. A student trained directly on real Bridge data does not solve any of the 72 official WidowX pilot episodes (0/72), which motivates the in-sim teacher. LIBERO uses the official human demonstrations without modification. On the official WidowX inventory, the yaw-aligned teacher solves 94/96 episodes.

\section{Bridge/WidowX Runtime Comparison}

We compare the typed-readout deployment condition (OFG PICK, Pointing PLACE) with the Embodied-R1 base model on the same four Bridge/WidowX tasks. Both conditions use collision-enabled CuRobo execution. Embodied-R1 generates PICK and PLACE coordinates autoregressively, whereas the typed readouts directly decode OFG PICK and Pointing PLACE outputs.

\begin{table}[!htbp]
\centering
\small
\setlength{\tabcolsep}{3pt}
\begin{tabularx}{\columnwidth}{@{}Yrrrr@{}}
\toprule
System & Success & \shortstack{Wall time\\(s)} & \shortstack{Time/ep.\\(s)} & Speedup \\
\midrule
Embodied-R1 + CuRobo & 50/96 (52.1) & 1200.1 & 12.50 & 1.00$\times$ \\
\textbf{Typed readouts + CuRobo (contract system)} & \textbf{70/96 (72.9)} & \textbf{653.3} & \textbf{6.81} & \textbf{1.84$\times$} \\
\bottomrule
\end{tabularx}
\caption{Four-task Bridge/WidowX success and execution time. Both systems use collision-enabled CuRobo. Speedup is computed from total wall time relative to Embodied-R1.}
\label{tab:bridge-runtime-comparison}
\end{table}

The typed readouts use 45.6\% less recorded wall time than Embodied-R1 while improving aggregate task success by 20.8 percentage points.

\section{Evaluation Protocols, Seeds, and Confidence Intervals}

All robot results use the official episode inventories: SimplerEnv WidowX (4 tasks $\times$ 24 episodes, replan 2), SimplerEnv Google Robot visual matching (pick coke can $12\times25$, move near $4\times60$, replan 4), and LIBERO (40 tasks $\times$ 50 official initial states, deterministic head, replan 8). Success is the official evaluator's final-step task completion. Success-rate intervals are Wilson 95\% confidence intervals; differences between two configurations are assessed with a layout-piece-paired bootstrap (20{,}000 resamples) implemented in the evaluation code of the project archive.

\paragraph{Training-seed protocol.}
Reported robot-learning results are obtained with multiple training seeds per benchmark: three for WidowX, three for Google Robot, and two for LIBERO. The reported WidowX success rate (78.1\%) is the mean over the three training seeds. Each WidowX training seed is evaluated with two evaluation seeds (42 and 43) on the full four-task inventory, so the reported WidowX rates pool $3\times2\times96=576$ episodes (144 per task). The reported Google Robot success rate (73.9\%) is the mean over the three training seeds (71.2\%, 73.7\%, and 76.8\%). Each Google Robot training seed is evaluated with the same two evaluation seeds (42 and 43) on the full two-task inventory, so the reported Google Robot rates pool $3\times2\times540=3240$ episodes (1080 per training seed: 769, 796, and 829 successes). Per-seed records are retained in the project archive together with the evaluation episode inventories.

\paragraph{Confidence intervals.}
Table~\ref{tab:wilson-ci} lists Wilson 95\% intervals for the reported success rates, computed from the number of successful episodes out of $n$ evaluation episodes. For the real robot, differences between the two systems are given as Newcombe--Wilson 95\% intervals built from these Wilson intervals: $+28.0$ points over all 150 trials ($[17.5,\,37.7]$), and $+32.0$ ($[12.6,\,48.3]$), $+32.0$ ($[13.8,\,47.5]$), and $+20.0$ ($[3.2,\,35.5]$) points for no distractor, yellow cylinder, and red cylinder.

\begin{table}[!htbp]
\centering
\footnotesize
\setlength{\tabcolsep}{3pt}
\begin{tabular*}{\columnwidth}{@{\extracolsep{\fill}}lrcc@{}}
\toprule
Result & $n$ & Success (\%) & Wilson 95\% CI \\
\midrule
\multicolumn{4}{@{}l}{\emph{Main results}} \\
\hspace{0.7em}WidowX (3 seeds pooled) & 576 & 78.1 & [74.6, 81.3] \\
\hspace{0.7em}Google Robot (3 seeds pooled) & 3240 & 73.9 & [72.3, 75.4] \\
\hspace{0.7em}LIBERO & 2000 & 86.3 & [84.7, 87.7] \\
\hspace{0.7em}LIBERO Spatial & 500 & 74.0 & [70.0, 77.7] \\
\hspace{0.7em}LIBERO Object & 500 & 99.0 & [97.7, 99.6] \\
\hspace{0.7em}LIBERO Goal & 500 & 83.4 & [79.9, 86.4] \\
\hspace{0.7em}LIBERO Long & 500 & 88.8 & [85.7, 91.3] \\
\midrule
\multicolumn{4}{@{}l}{\emph{Module-removal probes, WidowX (3 seeds pooled)}} \\
\hspace{0.7em}intact & 576 & 75.5 & [71.8, 78.9] \\
\hspace{0.7em}w/o typed (training) & 576 & 73.1 & [69.3, 76.6] \\
\hspace{0.7em}w/o pixel path & 576 & 58.0 & [53.9, 62.0] \\
\hspace{0.7em}w/o typed (test time) & 576 & 53.1 & [49.0, 57.2] \\
\midrule
\multicolumn{4}{@{}l}{\emph{Module-removal probes, Google Robot}} \\
\hspace{0.7em}intact (3 seeds pooled) & 3240 & 73.9 & [72.3, 75.4] \\
\hspace{0.7em}w/o typed (training) & 540 & 60.4 & [56.2, 64.4] \\
\hspace{0.7em}w/o pixel path & 540 & 67.8 & [63.7, 71.6] \\
\midrule
\multicolumn{4}{@{}l}{\emph{Module-removal probes, LIBERO}} \\
\hspace{0.7em}intact & 2000 & 87.9 & [86.4, 89.3] \\
\hspace{0.7em}w/o typed (training) & 2000 & 68.5 & [66.4, 70.5] \\
\hspace{0.7em}w/o pixel path & 2000 & 67.6 & [65.5, 69.6] \\
\hspace{0.7em}w/o typed (test time) & 2000 & 54.1 & [51.9, 56.3] \\
\midrule
\multicolumn{4}{@{}l}{\emph{Real robot, $\pi_{0.5}$ / ours}} \\
\hspace{0.7em}$\pi_{0.5}$, all scenes & 150 & 52.7 & [44.7, 60.5] \\
\hspace{0.7em}Ours, all scenes & 150 & 80.7 & [73.6, 86.2] \\
\hspace{0.7em}$\pi_{0.5}$, no distractor & 50 & 40.0 & [27.6, 53.8] \\
\hspace{0.7em}Ours, no distractor & 50 & 72.0 & [58.3, 82.5] \\
\hspace{0.7em}$\pi_{0.5}$, yellow cyl. & 50 & 52.0 & [38.5, 65.2] \\
\hspace{0.7em}Ours, yellow cyl. & 50 & 84.0 & [71.5, 91.7] \\
\hspace{0.7em}$\pi_{0.5}$, red cyl. & 50 & 66.0 & [52.2, 77.6] \\
\hspace{0.7em}Ours, red cyl. & 50 & 86.0 & [73.8, 93.0] \\
\bottomrule
\end{tabular*}
\caption{Wilson 95\% confidence intervals for the reported success rates ($n$: evaluation episodes). Probe rows follow the configurations of Table~\ref{tab:probe-config}; cyl.: cylinder distractor.}
\label{tab:wilson-ci}
\end{table}

\section{Per-Task Breakdowns}

\begin{table}[!htbp]
\centering
\small
\setlength{\tabcolsep}{3pt}
\begin{tabular*}{\columnwidth}{@{\extracolsep{\fill}}lccccc@{}}
\toprule
Suite & Spatial & Object & Goal & Long & Total \\
\midrule
Count & 370/500 & 495/500 & 417/500 & 444/500 & \textbf{1726/2000} \\
Rate (\%) & 74.0 & 99.0 & 83.4 & 88.8 & \textbf{86.3} \\
\bottomrule
\end{tabular*}
\caption{LIBERO per-suite success of the configuration reported in the main paper.}
\label{tab:libero-per-suite}
\end{table}

\section{Module-Removal Probe Configurations}

Table~\ref{tab:probe-config} lists the configurations behind the module-removal study in the main paper. Test-time removal zeroes the typed outputs of the running module, training-time removal retrains the expert without typed tokens, and the last probe removes the expert's own pixel path so that it sees only the frozen module's typed and dense tokens. Probes use the open per-benchmark configurations; the Google inference-time probe zeroes both per-task-family experts.

\begin{table*}[!t]
\centering
\footnotesize
\setlength{\tabcolsep}{3pt}
\begin{tabularx}{\textwidth}{@{}llY@{}}
\toprule
Probe & Benchmark & Configuration and result (successful/total episodes, success rate in \%) \\
\midrule
w/o typed (test time) & WidowX & typed outputs zeroed, three training seeds pooled: 450/576 (78.1) $\rightarrow$ 306/576 (53.1) \\
w/o typed (test time) & Google & two-expert system, both experts' typed outputs zeroed: success falls by 44.1 points \\
w/o typed (test time) & LIBERO & main-table checkpoint: 1726/2000 (86.3) $\rightarrow$ 1082/2000 (54.1) \\
w/o typed (training) & WidowX & retrained without typed tokens, three training seeds pooled: 435/576 (75.5) $\rightarrow$ 421/576 (73.1) \\
w/o typed (training) & Google & retrained without typed tokens: 326/540 (60.4), a fall of 13.1 points from the matched intact run; move near falls by 27.5 points \\
w/o typed (training) & LIBERO & single-stage seed-1 recipe: 1758/2000 (87.9) $\rightarrow$ 1370/2000 (68.5); Goal suite 80.8 $\rightarrow$ 9.0 \\
typed + dense tokens only & WidowX & no pixel path, three training seeds pooled: 334/576 (58.0; seeds 59.9/56.2/57.8) vs.\ intact 435/576 (75.5) \\
typed + dense tokens only & Google & no pixel path: 366/540 (67.8) vs.\ intact 2394/3240 (73.9) \\
typed + dense tokens only & LIBERO & no pixel path: 1352/2000 (67.6) vs.\ intact 1758/2000 (87.9) \\
\bottomrule
\end{tabularx}
\caption{Module-removal probes in the main paper. Arrows go from the intact system to the probed one, and the changes in points reported in the main paper are taken against the matched intact run; the last three rows show the expert without its own pixel path (frozen-module typed and dense tokens only).}
\label{tab:probe-config}
\end{table*}

\section{Real-Robot Protocol}

The $\pi_{0.5}$ baseline and our model are trained separately with the same training method and the same demonstration data, then evaluated fully autonomously on an AgileX PiPER through the same dual-camera perception-to-control stack. Three visual contexts are used (no distractor, yellow-cylinder distractor, red-cylinder distractor), 50 trials per context per system. The endpoint is full task completion: the designated part of the white composite object must be grasped and lifted, positioned upright in the green tray, and stably released. Each failed trial is coded with exactly one failure stage: pre-lift grasp failure, post-grasp transfer/drop, tray arrival without upright release, or uncertain. Table~\ref{tab:real-robot-deployment} gives the per-scene counts, the failure-stage counts, and the relative latency plotted in the main paper.

\begin{table}[t]
\centering
\small
\setlength{\tabcolsep}{2.0pt}
\begin{tabular*}{\columnwidth}{@{\extracolsep{\fill}}lccc@{}}
\toprule
Scene success & $\pi_{0.5}$ & Ours & $\Delta$ \\
\midrule
No distractor & 20/50 (40.0) & \textbf{36/50 (72.0)} & +32.0 \\
Yellow cylinder & 26/50 (52.0) & \textbf{42/50 (84.0)} & +32.0 \\
Red cylinder & 33/50 (66.0) & \textbf{43/50 (86.0)} & +20.0 \\
\midrule
All three scenes & 79/150 (52.7) & \textbf{121/150 (80.7)} & \textbf{+28.0} \\
\midrule
Latency (rel.\ to ours) & 2.87$\times$ & \textbf{1.00$\times$} & -- \\
\bottomrule
\end{tabular*}
\vspace{2pt}
\begin{tabular*}{\columnwidth}{@{\extracolsep{\fill}}lcccc@{}}
\toprule
Failure stage & Grasp & Transfer & Tray & Uncertain \\
\midrule
Count (/150) & $47\!\rightarrow\!16$ & $8\!\rightarrow\!9$ & $13\!\rightarrow\!4$ & $3\!\rightarrow\!0$ \\
$\Delta$ (pp) & \textbf{-20.7} & +0.7 & -6.0 & -2.0 \\
\bottomrule
\end{tabular*}
\caption{Autonomous PiPER outcomes behind the real-robot results figure of the main paper. Success is count/trials (\%); failures show $\pi_{0.5}\rightarrow$ours for pre-lift grasp, post-grasp transfer/drop, tray arrival without upright release, and uncertain cases.}
\label{tab:real-robot-deployment}
\end{table}

\FloatBarrier

\section{Artifact and Environment Records}

\paragraph{Environment snapshots.}
The archived records separate expert training, SimplerEnv deployment, and transferred-head environments. Expert-head training and evaluation use NVIDIA A100-PCIE-40GB GPUs on Rocky Linux 9.4 with an AMD EPYC 7542 host, Python 3.11.15, PyTorch 2.1.2 with CUDA 12.1, and Transformers 4.51.3. Deployment, adaptation, and NORA transfer use two NVIDIA RTX A6000 GPUs with 48 GB each on Ubuntu 20.04.6 LTS with two Intel Xeon Gold 6248R CPUs, Python 3.10.20, PyTorch 2.4.0 with CUDA 12.1, and Transformers 4.51.3. The CuRobo environment supports the planner-boundary check in Table~\ref{tab:curobo-boundary}.

\paragraph{Randomness and seeds.}
Experiment launchers propagate an explicit integer seed to
\texttt{PYTHONHASHSEED}, Python, NumPy, PyTorch, all visible CUDA devices where
applicable, data-loader generators, and simulator reset. Table~\ref{tab:seed-config}
lists the final seed settings and their role in training, selection, or
evaluation. Evaluation episode identities are fixed before comparison;
stochastic simulator resets use the recorded base seed plus episode index.
Unless a row explicitly reports a sweep, a seed is a reproducibility setting
rather than a tuned hyperparameter. Standard deviations and variances reported
below are sample statistics over seed-level metrics.

\begin{center}
\small
\setlength{\tabcolsep}{3pt}
\begin{tabularx}{\columnwidth}{@{}P{0.29\columnwidth}P{0.18\columnwidth}Y@{}}
\toprule
Protocol & Seed(s) & Role and deterministic settings \\
\midrule
Pointing/\allowbreak OFG/\allowbreak VTG expert training
& 42
& Default \texttt{--seed}; propagated by \texttt{accelerate.set\_seed}; validation selects the reported checkpoint. \\

Learned five-way router
& 27
& Default \texttt{ROUTER\_SEED}; fixed full-context training inventory and 300 epochs. \\

Source-conditioned Stack Stage C
& 20260722
& Fixed optimization/validation/test manifests; epoch three selected on validation before frozen test evaluation. \\

Bridge/WidowX evaluation
& 42/\allowbreak 43
& Main reported comparisons; every training seed is evaluated with both seeds on the full four-task inventory; fixed task/episode IDs and simulator reset from base seed plus episode index. \\

Google Robot evaluation
& 42/\allowbreak 43
& Main reported comparisons; fixed task/episode IDs and simulator reset from base seed plus episode index. \\

Bridge/WidowX repeatability evaluation
& 123/\allowbreak 456/\allowbreak 789
& Three complete four-task runs obtain 67/96 each: mean 69.8\%, standard deviation 0.0 points, and variance 0.0 points$^2$. \\

Stack ROI repeatability evaluation
& 42/123
& Both runs obtain 24/24: mean 100.0\%, standard deviation 0.0 points, and variance 0.0 points$^2$. \\

Google-domain adaptation
& Pointing: 41; OFG: 41/45/49
& OFG source-hit is 100\% for all seeds; contact error is $13.10\!\pm\!3.42$ px with variance $11.72$ px$^2$; seed 41 is selected. \\

NORA OFG closed-loop evaluation
& 42/43/46
& Success is 92.0/92.0/84.0\%: mean 89.3\%, standard deviation 4.6 points, and variance 21.3 points$^2$. \\

SAT stability check
& 0/1/2
& All seeds obtain 99/150 (66.0\%): standard deviation 0.0 points and variance 0.0 points$^2$. \\
\bottomrule
\end{tabularx}
\captionof{table}{Seed configuration for reported training, selection, transfer, and evaluation protocols.}
\label{tab:seed-config}
\end{center}

The seed arguments, fixed episode inventories, split manifests, and selection
records are retained in the launchers and machine-readable result
manifests of the project archive. Physical PiPER trials are indexed recorded rollouts rather than
simulator-seeded resets.

\paragraph{Data preparation.}
A script of the project archive materializes the evaluation inventory before inference. VABench-P, VABench-V, FSD, and Part-Affordance-2K use their official evaluation parquet files in repository row order without random resplitting. Bridge/WidowX uses the official SimplerEnv condition inventory, with each rollout identified by task, base seed, and episode index. The script records resolved paths, parquet row counts, SHA-256 hashes, and episode identifiers. Third-party benchmark and simulator assets are referenced through their original sources rather than redistributed. A schema-preserving smoke subset remains separate from the full evaluation records and is not used to compute paper metrics.

\paragraph{Training evidence.}
The author archive retains source-backed scheduler logs, validation curves, checkpoint-save events, and representative predictions for the selected experts. Termination states are preserved so that a validation-selected intermediate checkpoint is not presented as evidence of a completed schedule. The Stage-C records additionally preserve source/distractor split manifests, optimizer groups, adapter-remapping checks, and frozen-test summaries.

\paragraph{Integrity.}
The private archive includes weight and dataset manifests with SHA-256 entries and a verification script for required paths. Before release, upstream model and dataset licenses will be checked and only project-owned source and redistributable components will be published.

\end{document}